\documentclass[10pt]{article}
\usepackage{fontspec}
\usepackage{mathptmx}
\usepackage[scaled=0.95]{roboto}
\usepackage{microtype}
\usepackage[letterpaper,margin=0.75in,columnsep=0.25in]{geometry}
\usepackage{graphicx}
\usepackage[caption=false,font=footnotesize]{subfig}
\usepackage[font=small,labelfont=bf,labelsep=period]{caption}
\usepackage{booktabs}
\usepackage{amsmath}
\usepackage{xspace}
\usepackage{xcolor}
\usepackage{pifont}
\usepackage{placeins}
\usepackage[round]{natbib}
\usepackage[skins]{tcolorbox}
\usepackage{titlesec}
\usepackage{hyperref}

\definecolor{trbox}{HTML}{F2F2F2}
\definecolor{trlink}{HTML}{1F4E9A}
\hypersetup{colorlinks=true,linkcolor=trlink,citecolor=trlink,urlcolor=trlink}

\titleformat{\section}{\normalfont\large\bfseries}{\thesection}{0.8em}{}
\titleformat{\subsection}{\normalfont\normalsize\bfseries}{\thesubsection}{0.8em}{}
\titlespacing*{\section}{0pt}{14pt plus 3pt minus 2pt}{6pt}
\titlespacing*{\subsection}{0pt}{10pt plus 2pt minus 2pt}{4pt}
\titlespacing*{\paragraph}{0pt}{4pt plus 1pt}{0.8em}

\hypersetup{pdftitle={Token Arbitrage: Asymmetric Test-Time Scaling for an Efficient Agentic Serving System}}
\title{Token Arbitrage: Asymmetric Test-Time Scaling for an Efficient Agentic Serving System}
\newcommand{\sys}{TokenArb\xspace}
\newcounter{tralgorithm}
\newcounter{tralgline}

\ifdefined\XeTeXversion
\newcommand{\panelref}[3]{\ref{#1}}
\newcommand{\algref}[1]{\ref{alg:turn}}
\else
\newcommand{\algref}[1]{#1}
\newcommand{\panelref}[3]{\ref{#2}#3}
\fi
\newcommand{\abstracttext}{Agents now run long tasks in turns, one LLM reply after another, and every turn adds frontier-model tokens to the cost of a task.
The frontier model alone solves the most tasks at the highest cost, and a small model alone is cheap but solves fewer of them.
Our insight is that the two models should scale in opposite directions within each turn, the frontier model down and the small model up.
We present \sys, a training-free serving system that raises the intelligence per dollar by offloading part of the frontier model's decode to small-model deployments with \emph{asymmetric test-time scaling}.
The frontier model opens each turn and keeps writing while it is uncertain.
Then, the small model generates the remainder in several parallel attempts, and the first valid one is committed without a judge.
\sys runs as a deployment overlay on any pair of frontier and small models that a provider already serves.
Across two open-weight frontier models, two small models and two agentic benchmarks, \sys is \textbf{34\nobreakdash--65\%} cheaper per task than the frontier model alone and solves 85.1\nobreakdash--99.5\% as many tasks, which corresponds to \textbf{1.4\nobreakdash--2.9$\times$} as many solved tasks per dollar.}
\newcommand{\correspondence}{Changsu Kim (\href{mailto:changsu.kim@mangoboost.io}{changsu.kim@mangoboost.io}), Jinwoo Park (\href{mailto:jinwoo.park@mangoboost.io}{jinwoo.park@mangoboost.io})}
\begin{document}

\ifdefined\XeTeXversion
\twocolumn[{%
\begin{tcolorbox}[enhanced,colback=trbox,colframe=trbox,boxrule=0pt,arc=5mm,
  left=8mm,right=8mm,top=7mm,bottom=6mm,width=\textwidth]
  \includegraphics{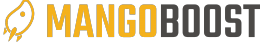}\par\vspace{5mm}
  {\sffamily\fontsize{21}{25}\selectfont\bfseries\raggedright Token Arbitrage: Asymmetric Test-Time Scaling for an Efficient Agentic Serving System\par}
  \vspace{4mm}
  {\sffamily\small\bfseries\raggedright Jinwoo~Park, Hyunjoon~Cho, Eunjin~Baek, Giseong~Kim, Gwangin~Kim, Kyeongmin~Kim, Hyunwoo~Ahn, Haseung~Bong, Eunhoo~Lee, Changsu~Kim\par}
  \vspace{1mm}
  {\sffamily\small MangoBoost\par}
  \vspace{4mm}
  {\normalsize \abstracttext\par}
  \vspace{5mm}
  {\small\raggedright \textbf{Correspondence:} \correspondence\par}
  {\small \textbf{Date:} December 30, 2026\par}
\end{tcolorbox}
\vspace{6mm}}]
\else
\maketitle
\begin{center}
\textbf{Jinwoo~Park, Hyunjoon~Cho, Eunjin~Baek, Giseong~Kim, Gwangin~Kim, Kyeongmin~Kim, Hyunwoo~Ahn, Haseung~Bong, Eunhoo~Lee, Changsu~Kim}

\begin{tabular}{c}
\includegraphics{figures/logo.pdf}\\[4pt]
\textsf{December 30, 2026}
\end{tabular}
\end{center}
\begin{abstract}
\abstracttext
\end{abstract}
\noindent\textbf{Correspondence:} \correspondence
\fi

\section{Introduction}

Agents have become the largest users of LLMs.
On OpenRouter, agents' share of all tokens increased from 19\% in December 2025 to 79\% in November 2026 \citep{openrouter2026stateofai}.
An agent completes a task over many turns.
In each turn, a frontier model \citep{glm5,deepseekv4,kimik3} reads the accumulated transcript of the task and generates a reasoning trace, often thousands of tokens long, and an answer with an action such as a tool call.
The agent executes the action and appends the result to the transcript, which the frontier model reads in the next turn.
The serving cost of agents grows with the length of the tasks that they can complete, which doubles about every 3.6 months \citep{metr2026capability}, and with the number of output tokens per turn, which doubled within ten months \citep{openrouter2026stateofai}.

For long-horizon agents, the cost of frontier decoding limits the \emph{intelligence per dollar}, which we define as the number of tasks that an agent solves per dollar of serving cost.
In our measurements, the frontier model alone spends 96\nobreakdash--99\% of its GPU time on \emph{decode}, the generation of output tokens, although output accounts for only 4\nobreakdash--26\% of the tokens of a task.
This is because most input tokens repeat earlier turns and are read from the prefix cache, while output tokens are generated autoregressively.

An efficient serving system for long-horizon agents must satisfy two requirements.
First, the system should reduce the number of tokens that the frontier model decodes while retaining most of the intelligence of the agent.
Second, the system should run on the deployments that inference providers already operate \citep{togetherinference2026,fireworksinference2026,mangoinference2026,deepinfra2026,baseten2026}.
A provider serves each model on a separate deployment, whose engine and kernels are optimized and tuned for that model.
A system that changes the engine or the kernels would require each deployment to be rebuilt and optimized again.

Existing approaches satisfy these requirements only in part.
LLM routers \citep{ong2024routellm,mtrouter2026} select one model for each task or turn, and every turn that remains on the frontier model keeps its full cost.
Hybrid decoders \citep{relaygen2026,rstitch2025,pan2025specreason} divide a response between two models, but in most of them the frontier model remains involved throughout the response to verify, rewrite or continue the output of the small model.
Several of them also rely on a shared tokenizer, access to hidden states, colocation on the same GPUs or a trained classifier \citep{rstitch2025,tandemtransformers2024,pan2025specreason,r2r2025,tandem2026}, which existing deployments rarely provide.

\newpage
\begin{figure}[t]
\centering
\includegraphics[width=\columnwidth]{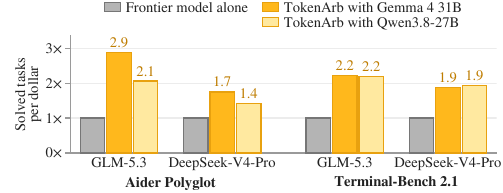}%
\caption{Solved tasks per dollar of \sys, relative to the frontier model alone.}
\label{fig:tasks-per-dollar}
\end{figure}

In this paper, we present \sys, a serving system for long-horizon agents based on \emph{asymmetric test-time scaling}.
Our insight is that a frontier model and a small model should scale in opposite directions within each turn.
The frontier model scales down to the opening of the turn and continues only while it is uncertain.
The small model scales up and generates the remainder in several parallel attempts, which increase the reliability of the turn.
The intelligence of the agent depends on the frontier model, which this division keeps involved throughout the task.
The frontier model reads the result of every turn and generates a part of the next one.
The division also reduces the serving cost, since a small model decodes a token at only 4\nobreakdash--6\% of the cost of a frontier model.
Even several attempts by the small model cost far less than the frontier output that they replace.

Realizing asymmetric test-time scaling raises two challenges within each turn.
The first is to identify the point at which the frontier model can stop, which differs across turns.
\sys determines it from the entropy of the frontier model's predictions and hands off the turn once the entropy remains low.
This \emph{entropy-triggered hand-off} requires no additional model (\S\ref{sec:trigger}).
The second is to maintain the reliability of the turn.
A single small-model attempt can enter a repetition loop or generate an action that the agent cannot parse.
Given the low cost of small-model tokens, \emph{hedged offload} runs several attempts in parallel and commits the first valid one without a judge (\S\ref{sec:racing}).

Supporting any model pair on existing deployments raises a third challenge.
Models on separate deployments have only text as a common interface, and each exchange between them requires a new request.
\sys therefore hands off at most once per turn, computes the entropy from log-probabilities that existing serving engines provide, and issues each attempt as an ordinary request.
It operates as a \emph{deployment overlay} in front of the existing endpoints (\S\ref{sec:offtheshelf}).
The agent sees \sys as a new model, while the two deployments remain unchanged and neither model requires additional training.
The two models can also run at different providers and on GPUs from different vendors.

We evaluate \sys on eight combinations of two open-weight frontier models, two small models and two agentic benchmarks.
\sys reduces the cost per task by \textbf{34\nobreakdash--65\%} relative to the frontier model alone and solves 85.1\nobreakdash--99.5\% as many tasks.
This corresponds to \textbf{1.4\nobreakdash--2.9$\times$} as many solved tasks per dollar, as Figure~\ref{fig:tasks-per-dollar} shows, where the cost of a task is the GPU cost of its tokens.
With GLM-5.3 and Gemma~4~31B on Aider Polyglot, \sys reduces the cost by \textbf{65\%} and solves \textbf{99.5\%} as many tasks as the frontier model alone.

In summary, we make three contributions.
\begin{itemize}
\item \textbf{Asymmetric test-time scaling.}
We propose to scale a frontier model down and a small model up within each turn, which reduces the serving cost while the frontier model still contributes to every turn (\S\ref{sec:design-atts}).
\item \textbf{Deployment overlay.}
We design \sys as a layer in front of any pair of models that a provider already serves.
It requires no training, no dedicated GPUs and no changes to the agent (\S\ref{sec:offtheshelf}).
\item \textbf{Intelligence per dollar on agentic benchmarks.}
We evaluate the cost and the intelligence of \sys against each model alone, LLM routers and test-time scaling of a small model (\S\ref{sec:eval}).
\end{itemize}
\section{Background}

\subsection{Long-horizon agents}\label{sec:bg-prices}

An agent solves a task through a long sequence of model calls \citep{yuan2026agentic}, most of which run without human input \citep{liu2026copilot}.
Since each call processes the transcript of all previous turns, the input of an agent far exceeds its output \citep{yuan2026agentic}.
Prefix caching, however, removes most of the cost of this input.
A serving engine retains the KV cache of the tokens that it has processed and reuses it for any later prompt with the same prefix \citep{sglang,qin2025mooncake}.
Each prompt of an agent extends the previous one, and only the tokens that are not yet in the cache require \emph{prefill}, the processing of input tokens.
In agent runs without cache eviction, 84.6--99.5\% of the input tokens are served from the prefix cache \citep{yuan2026agentic}.

The output, in contrast, remains expensive, since it is generated autoregressively.
Prefill processes the tokens of a prompt in parallel, while decode loads the model weights and the KV cache at every step to generate a single token \citep{patel2024splitwise,zhong2024distserve}.
Published measurements attribute 91.0--98.6\% of the model serving time of five agentic benchmarks to decode \citep{yuan2026agentic}.

\subsection{Test-time scaling}\label{sec:bg-tts}

Test-time scaling improves the answers of a model with additional compute at inference time \citep{s1_2025,snell2024scaling,brown2024monkeys}.
It either extends the reasoning before the answer \citep{guo2025deepseekr1} or generates several attempts in parallel and selects one \citep{wang2022selfconsistency,brown2024monkeys}.
Both forms increase the number of output tokens and therefore the serving cost.

In addition, test-time scaling with parallel attempts is difficult to use in agents, since the common methods for selecting an attempt do not readily apply.
The output of a turn combines reasoning, plans and actions, and its quality often becomes visible only in later turns.
A majority vote \citep{wang2022selfconsistency} requires final answers that can be compared directly, and a trained verifier \citep{cobbe2021verifiers} does not easily generalize across tasks.
\section{Motivation and Challenges}

\begin{figure}[t]
\centering
\ifdefined\XeTeXversion
\subfloat[Tokens and GPU time of the frontier model alone\label{fig:split}]{\includegraphics{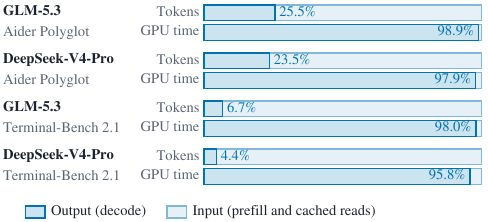}}\\
\subfloat[Cost per token relative to decode on GLM-5.3\label{fig:prices}]{\includegraphics{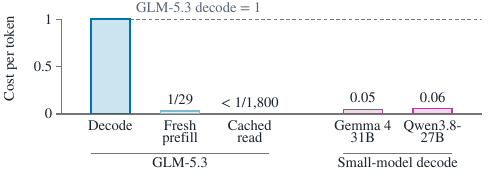}}\\[4pt]%
\else
\begin{tabular}{c}
\includegraphics{figures/figure2a.pdf}\\
\textsf{(a) Tokens and GPU time of the frontier model alone}\\[6pt]
\includegraphics{figures/figure2b.pdf}\\
\textsf{(b) Cost per token relative to decode on GLM-5.3}
\end{tabular}
\fi
\caption{Cost structure of an agentic task.}\label{fig:cost-structure}

\end{figure}

\subsection{Problem}

\paragraph{Limits of a single model.}
Among single models, the frontier model achieves the highest task success rate, but it generates every token at a high cost.
A small model alone is much cheaper, but it lacks the capability to solve as many tasks as the frontier model.
The two models therefore lie at opposite ends of the trade-off between cost and intelligence, which motivates a design in which both contribute to the same task.

\paragraph{Dominance of decode.}
To identify where the cost of an agent can be reduced, we measure the GPU time and cost of input and output tokens for two open-weight frontier models, GLM-5.3 \citep{glm5} and DeepSeek-V4-Pro \citep{deepseekv4}, and two small models, Gemma~4~31B \citep{gemma4} and Qwen3.8-27B \citep{qwen38}, on Aider Polyglot \citep{aider-polyglot} and Terminal-Bench~2.1 \citep{terminal-bench}.
Decode accounts for almost all of the GPU time that a frontier model spends on an agentic task, since the prefix cache serves most of the input (\S\ref{sec:bg-prices}).
Figure~\panelref{fig:split}{fig:cost-structure}{a} shows that output is only 4\nobreakdash--26\% of the tokens, yet its decode takes 96\nobreakdash--99\% of the GPU time.
In these measurements, all four models run with speculative decoding, which is DSpark \citep{dspark2026} for DeepSeek-V4-Pro and multi-token prediction \citep{gloeckle2024better,deepseekv3} for the others.

\begin{figure*}[t]
\centering
\includegraphics[width=\textwidth]{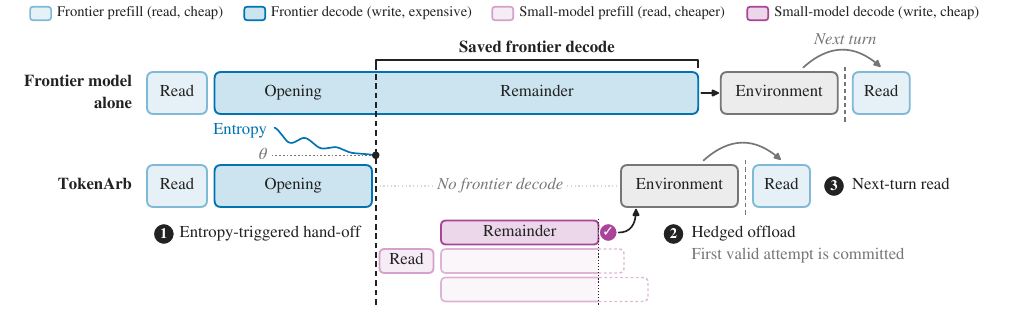}
\caption{Execution of a handed-off turn in \sys, compared to the frontier model alone.
Block widths are schematic.}\label{fig:design}
\end{figure*}

\subsection{Opportunities}

\paragraph{Opportunity \#1: Asymmetry in token cost.}
The cost of a token depends strongly on the model that processes it and on whether it is decoded or prefilled, as Figure~\panelref{fig:prices}{fig:cost-structure}{b} shows.
Decoding a token on a small model costs only 0.05\nobreakdash--0.06 times as much as on GLM-5.3 and 0.04 times as much as on DeepSeek-V4-Pro.
On GLM-5.3, decoding a token costs 29$\times$ as much as prefilling it and more than 1,800$\times$ as much as reading it from the cache.
For both frontier models, decoding a token on a small model and prefilling it on the frontier model in the next turn together cost less than a tenth as much as frontier decode.

\paragraph{Opportunity \#2: Frontier intelligence across turns.}
A frontier model can contribute its intelligence to an entire agentic task without generating every output token.
If it opens each turn, it can respond to the outcome of the previous one.
A small model alone lacks the intelligence that many of these tasks require, but it solves more math and coding problems when it receives the beginning of the response of a larger model \citep{shepherding2026}.
This suggests that the two models can share a turn, in which the frontier model generates the opening and the small model generates the remainder.

\paragraph{Insight.}
These opportunities suggest an asymmetric division of test-time compute within a turn, which we refer to as \emph{asymmetric test-time scaling}.
The frontier model can scale down to the opening of the turn, since it reads the result of the turn and can still take a different approach in the next one.
The small model can scale up to several parallel attempts at the remainder, which make the turn more reliable at a low cost.

\subsection{Challenges}\label{sec:challenges}

\paragraph{Challenge \#1: Intra-turn hand-off point.}
The point at which the frontier model stops affects both the cost and the quality of a turn.
If it stops too early, the small model must complete the turn without the necessary reasoning and can take a wrong action.
If it stops too late, the frontier model generates tokens that the small model could have generated.
Some turns consist of a routine action and others require the frontier model until their end, and the suitable point is not known in advance.

\paragraph{Challenge \#2: Unreliable small-model attempts.}\label{sec:mot-tail}
An attempt of the small model does not always complete the turn.
It can enter a loop of repeated text or return an invalid reply, such as one without an action that the agent can parse.
Both failures can waste the turn, and a loop also delays it.
Several attempts at the same prompt can avoid such a failure, but one must be selected when more than one is valid.
A frontier judge would reintroduce frontier decode, and a majority vote or a trained verifier does not readily apply to the turns of an agent (\S\ref{sec:bg-tts}).

\paragraph{Challenge \#3: Separate and evolving deployments.}
An inference provider serves each model on its own deployment, which can differ from that of another model in tokenizer, serving engine and GPU type.
Text is the only interface that these deployments share.
New frontier and small models are also released frequently.
The most suitable pair is difficult to predict from the performance of each model alone, since it also depends on how well the small model continues the text of the frontier model.
A provider must therefore be able to try new pairs and to replace either model at any time, which excludes designs that rely on a shared tokenizer, hidden states or a component trained for one pair.
\section{\sys Design}

Our goal is to reduce the cost per task while retaining most of the intelligence of the agent, on the deployments that already serve a frontier model and a small model.

\subsection{Asymmetric test-time scaling}\label{sec:design-atts}

\sys divides a turn into an \emph{opening}, which the frontier model generates, and a \emph{remainder}, which the small model generates in several parallel attempts.
This division retains the frontier model in every turn and spends additional test-time compute only where tokens are cheap.
\sys consists of three components, each of which addresses one challenge in \S\ref{sec:challenges}.
First, the \textbf{entropy-triggered hand-off} (Challenge \#1) decides when the small model takes over (\S\ref{sec:trigger}).
Second, \textbf{hedged offload} (Challenge \#2) protects the turn from the failure of a single attempt (\S\ref{sec:racing}).
Finally, the \textbf{deployment overlay} (Challenge \#3) passes only text between the two models through their existing endpoints, which leaves both deployments unchanged (\S\ref{sec:offtheshelf}).

\paragraph{Execution of a turn.}
As Figure~\ref{fig:design} shows, the frontier model reads the transcript and generates the opening, while \sys tracks the mean entropy of its last 64 tokens.
Once this mean falls below a threshold $\theta$, \sys stops the frontier model (\ding{182}) and requests $k$ parallel continuations of the opening from the small model.
\sys commits the first valid attempt, stops the others and returns the opening and the committed attempt to the agent as a single reply (\ding{183}).
The next turn starts again with the frontier model, whose prompt now contains the committed action and its result (\ding{184}).
If the mean entropy never falls below $\theta$, the frontier model generates the entire turn.

\subsection{Entropy-triggered hand-off}\label{sec:trigger}

\sys uses the uncertainty of the frontier model as the signal for the end of each opening.
It measures the uncertainty as the entropy of the next-token distribution, which is high while several continuations remain plausible and low once one continuation dominates.
This signal adapts to each turn and requires no additional model.
Our evaluation confirms that the small model can complete turns once the entropy is low (\S\ref{sec:eval-e2e}).

\paragraph{Hand-off rule.}
The rule hands off a turn once the mean entropy of the last 64 tokens is below a threshold $\theta$.
A single token is not a reliable indicator, since a few high-entropy connectives such as ``however'' and ``since'' alternate with many low-entropy tokens such as the remaining pieces of a word \citep{entropyminority2025}.
A window of 64 tokens spans a few sentences, and a mean below $\theta$ indicates that the frontier model is confident throughout this window.
\sys computes the entropy from the top-20 log-probabilities that the serving engine streams with each token.
These suffice because \sys only has to detect low entropy, where the most likely token holds nearly all of the probability.
A higher threshold hands off more turns and ends each opening earlier, which moves more decode to the small model.
Although one threshold serves all eight combinations of our main evaluation, the suitable value can depend on the models.
\sys therefore keeps $\theta$ as a parameter that its users can set.

\paragraph{Text interface.}
The hand-off passes the transcript and the opening to the small model as plain text, and the small model continues from the point at which the frontier model stopped.
Since no token IDs or hidden states are exchanged, models with different tokenizers can be paired.

\subsection{Hedged offload}\label{sec:racing}

Hedged offload maintains the reliability of a handed-off turn with several parallel small-model attempts.
When one attempt enters a loop or generates an invalid reply (\S\ref{sec:mot-tail}), another attempt at the same prompt can still succeed.
\sys places the additional attempts only on the small model, since several attempts of the frontier model would multiply the most expensive part of serving.
All attempts continue the same text and share one prefill through the prefix cache of the small model, and an additional attempt adds mainly inexpensive small-model decode.

\paragraph{Commit rule.}
The first valid attempt becomes the remainder of the turn, and \sys stops all others.
An attempt is valid if it terminates on its own and completes the turn with an action that the agent can parse.
If the opening already contains a part of the answer, the attempt completes this answer and only has to be non-empty and terminate on its own.
The rule does not judge the quality of an attempt, since the frontier model sees the result and can react to it in the next turn.
A stopped attempt costs only the tokens that it has generated up to this point.
If no attempt is valid, \sys commits the first that terminated on its own.
If none terminates, the frontier model generates the entire turn instead.

\paragraph{Session affinity.}
\sys sends all attempts of a task to one instance of the small-model deployment, the one with the fewest active tasks when the task starts.
The prefix cache of this instance retains the transcript across turns, which avoids prefilling the entire transcript at every hand-off.

\subsection{Deployment overlay}\label{sec:offtheshelf}\label{sec:overlay}

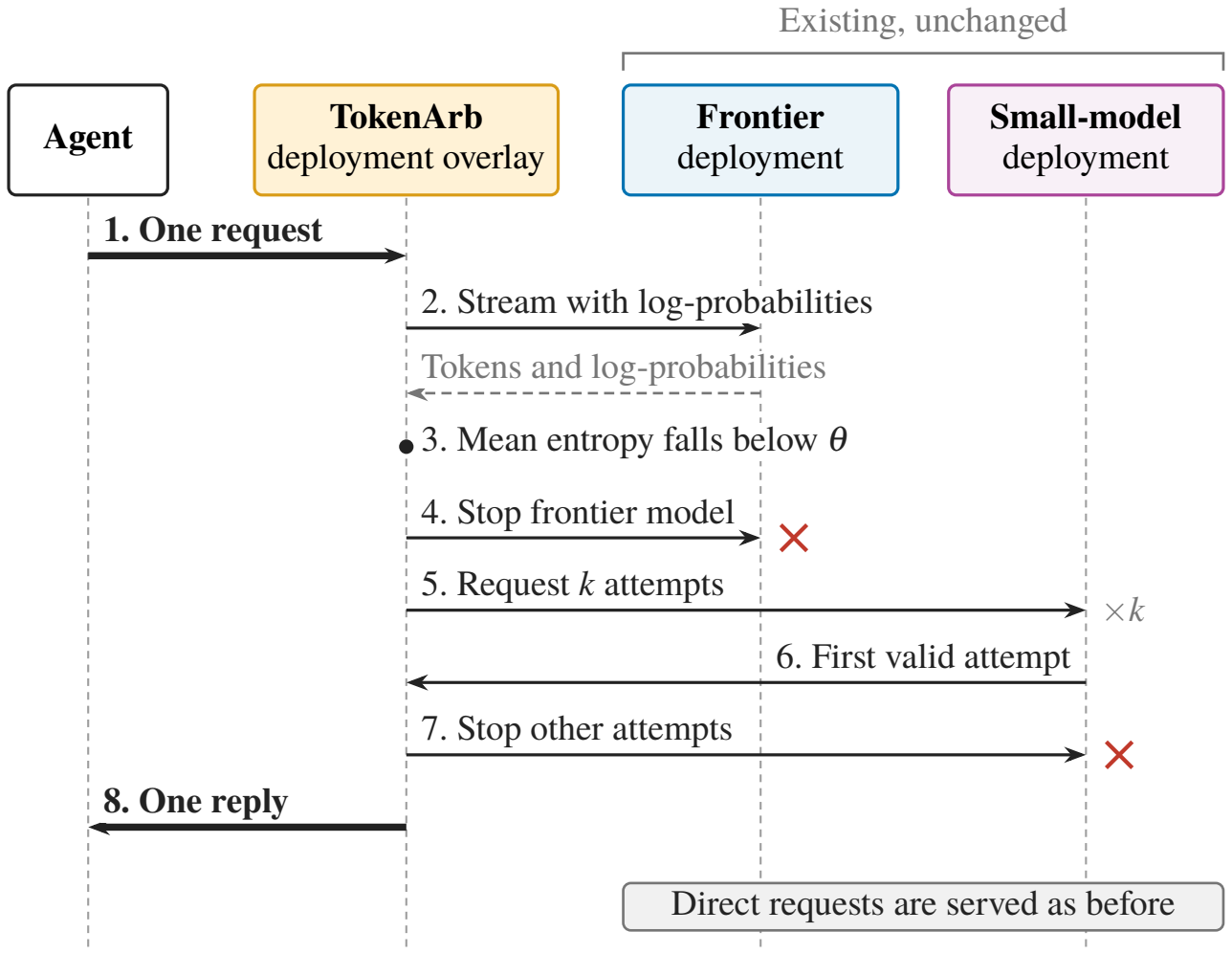
\begin{figure}[t]
\centering
\usetikzlibrary{arrows.meta}%
\definecolor{sqGold}{HTML}{FFB81C}%
\definecolor{sqFront}{HTML}{0173B2}%
\definecolor{sqSmall}{HTML}{AA4499}%
\definecolor{sqInk}{HTML}{222222}%
\definecolor{sqGray}{HTML}{767676}%
\definecolor{sqStop}{HTML}{C0392B}%
\begin{tikzpicture}[x=1mm, y=1mm, font=\scriptsize,
  >={Stealth[length=1.5mm, width=1.1mm]},
  head/.style={draw, rounded corners=1.5pt, line width=0.6pt, align=center, inner sep=1.2pt, minimum height=7.6mm},
  life/.style={sqGray!70, line width=0.4pt, dash pattern=on 1.5pt off 1.2pt},
  msg/.style={->, sqInk, line width=0.6pt},
  turn/.style={->, sqInk, line width=1.4pt},
  ret/.style={->, sqGray, line width=0.5pt, dash pattern=on 2pt off 1.2pt},
  lab/.style={inner sep=0.5pt, fill=white, anchor=south west, text=sqInk, yshift=0.25mm},
  stopx/.style={sqStop, line width=0.8pt},
]
\def\xA{6}\def\xT{28}\def\xF{52.5}\def\xS{75}\def\yEnd{-56}
\node[head, draw=sqInk, fill=white, minimum width=11mm] at (\xA, 0) {\textbf{Agent}};
\node[head, draw=sqGold!85!black, fill=sqGold!18, minimum width=21mm] at (\xT, 0) {\textbf{\sys}\\deployment overlay};
\node[head, draw=sqFront, fill=sqFront!8, minimum width=19mm] at (\xF, 0) {\textbf{Frontier}\\deployment};
\node[head, draw=sqSmall, fill=sqSmall!8, minimum width=19mm] at (\xS, 0) {\textbf{Small-model}\\deployment};
\foreach \x in {\xA, \xT, \xF, \xS} \draw[life] (\x, -4.0) -- (\x, \yEnd);
\draw[sqGray, line width=0.5pt] (\xF - 9.5, 4.8) -- (\xF - 9.5, 6) -- (\xS + 9.5, 6) -- (\xS + 9.5, 4.8);
\node[text=sqGray, inner sep=0pt] at (\xF + 11.25, 8.1) {Existing, unchanged};
\draw[turn] (\xA, -8) -- (\xT, -8);
\node[lab] at (\xA + 0.8, -8) {\textbf{1.\ One request}};
\draw[msg] (\xT, -13) -- (\xF, -13);
\node[lab] at (\xT + 0.8, -13) {2.\ Stream with log-probabilities};
\draw[ret] (\xF, -17.5) -- (\xT, -17.5);
\node[lab, text=sqGray] at (\xT + 0.8, -17.5) {Tokens and log-probabilities};
\fill[sqInk] (\xT, -21.2) circle[radius=0.5];
\node[lab] at (\xT + 0.8, -22.5) {3.\ Mean entropy falls below $\theta$};
\draw[msg] (\xT, -27.5) -- (\xF, -27.5);
\node[lab] at (\xT + 0.8, -27.5) {4.\ Stop frontier model};
\draw[stopx] (\xF + 1.4, -28.4) -- (\xF + 3.2, -26.6) (\xF + 1.4, -26.6) -- (\xF + 3.2, -28.4);
\draw[msg] (\xT, -32.5) -- (\xS, -32.5);
\node[lab] at (\xT + 0.8, -32.5) {5.\ Request $k$ attempts};
\node[anchor=west, text=sqGray, inner sep=0.5pt] at (\xS + 0.8, -32.5) {$\times k$};
\draw[msg] (\xS, -37.5) -- (\xT, -37.5);
\node[lab, anchor=south east] at (\xS - 0.8, -37.5) {6.\ First valid attempt};
\draw[msg] (\xT, -42.5) -- (\xS, -42.5);
\node[lab] at (\xT + 0.8, -42.5) {7.\ Stop other attempts};
\draw[stopx] (\xS + 1.4, -43.4) -- (\xS + 3.2, -41.6) (\xS + 1.4, -41.6) -- (\xS + 3.2, -43.4);
\draw[turn] (\xT, -47.5) -- (\xA, -47.5);
\node[lab] at (\xA + 0.8, -47.5) {\textbf{8.\ One reply}};
\node[draw=sqGray, fill=sqGray!10, text=sqInk, rounded corners=1.5pt, line width=0.5pt, minimum width=41.5mm, inner sep=1.5pt] at (\xF + 11.25, -53) {Direct requests are served as before};
\end{tikzpicture}%
\caption{One agent turn through the deployment overlay.}\label{fig:overlay}
\end{figure}

\sys operates as a deployment overlay, a serving layer that divides a turn between two existing deployments.
As Figure~\ref{fig:overlay} shows, the overlay receives one request from the agent, calls the endpoints of both deployments as an ordinary client and returns one reply.
Existing inference gateways forward each request to the endpoints of one model \citep{gatewayapiie,vllmrouter}, while the overlay divides one request between the endpoints of two models.

The overlay relies only on features that widely used serving engines such as SGLang \citep{sglang} and vLLM \citep{vllm} already provide.
These are streamed log-probabilities, prefix caching, continuation from a given prefix and cancellation of a running request.

\paragraph{Unchanged deployments.}
Each deployment retains its settings and optimizations, including speculative decoding, and continues to serve direct requests to its model.
A provider can replace either model by changing the endpoint that the overlay calls.

\paragraph{Heterogeneous clusters.}
The two models can run on GPUs from different vendors, at different providers and on different serving engines, since their deployments exchange only text.
A hand-off request for a prompt of about 20k tokens carries only 77.5\,KB, and the servers of the two models need neither colocation nor a fast interconnect.
In our evaluation, the small models run on a different GPU type at a second provider.

\paragraph{Implementation.}
We have implemented \sys as a Kubernetes service that runs inside a production-grade inference serving system.
The overlay updates the mean entropy as each frontier token arrives, cancels the frontier request at the hand-off and joins both parts of the turn into one OpenAI-compatible reply.

\subsection{Cost analysis}\label{sec:cost-model}

\begin{table}[t]
\caption{Prefill and decode cost per task.}\label{tab:labor}
\centering\small\setlength{\tabcolsep}{5.5pt}
\begin{tabular}{@{}lcc@{}}
\toprule
Cost of & Frontier model alone & \sys \\
\midrule
Frontier prefill & $R_0$ & $R_F$ \\
Frontier decode & $W_0$ & $W_F = (1-\omega)W_0$ \\
Small-model prefill & --- & $R_S$ \\
Small-model decode & --- & $W_S = \rho\lambda\omega W_0$ \\
\midrule
Total & $R_0 + W_0$ & $R_F + W_F + R_S + W_S$ \\
\bottomrule
\end{tabular}
\end{table}

\sys removes a part of the frontier decode, but each hand-off adds small-model decode and further prefill for both models.
It reduces the cost of a task when the removed decode costs more than the added decode and prefill.
We compare the total cost of a task rather than the cost of a turn, since a change in one turn affects the input and the number of later turns.

As Table~\ref{tab:labor} shows, the frontier model alone spends $R_0$ on prefill and $W_0$ on decode.
Under \sys, the frontier model spends $R_F$ on prefill, which also covers the small-model text in the transcript, and the small model spends $R_S$ on the prefill of the transcript and the opening.
All three prefill costs include cached input.
The \emph{saved share} $\omega$ is the share of the frontier decode that \sys removes.
The \emph{token ratio} $\lambda$ is the number of small-model output tokens, across all $k$ attempts, per frontier token that \sys removes.
The \emph{cost ratio} $\rho$ is the cost of a small-model output token relative to that of a frontier output token.
The cost $C$ of a task under \sys, relative to the cost $C_0$ of the frontier model alone, is then
\begin{equation}
\frac{C}{C_0} = \frac{R_F + (1-\omega)W_0 + R_S + \rho\lambda\omega W_0}{R_0 + W_0}.
\label{eq:gain}
\end{equation}
Prefill accounts for only 1\nobreakdash--4\% of the cost of the frontier model alone and 5\nobreakdash--10\% of the cost of \sys.
Omitting the prefill yields the approximation
\begin{equation}
\frac{C}{C_0} \approx 1 - \omega(1 - e), \qquad e = \rho\lambda,
\label{eq:approx}
\end{equation}
where $e$ is the cost of the small-model tokens that replace one unit of frontier decode cost.
Under this approximation, \sys costs less than the frontier model alone whenever $e < 1$, and its saving approaches $\omega$ as $e$ decreases.
In our measurements, $e$ is only 0.03\nobreakdash--0.10.
The saving therefore depends mainly on $\omega$.
\section{Evaluation}\label{sec:eval}

\begin{figure*}[t]
\centering
\ifdefined\XeTeXversion
\captionsetup[subfloat]{farskip=4pt}
\includegraphics{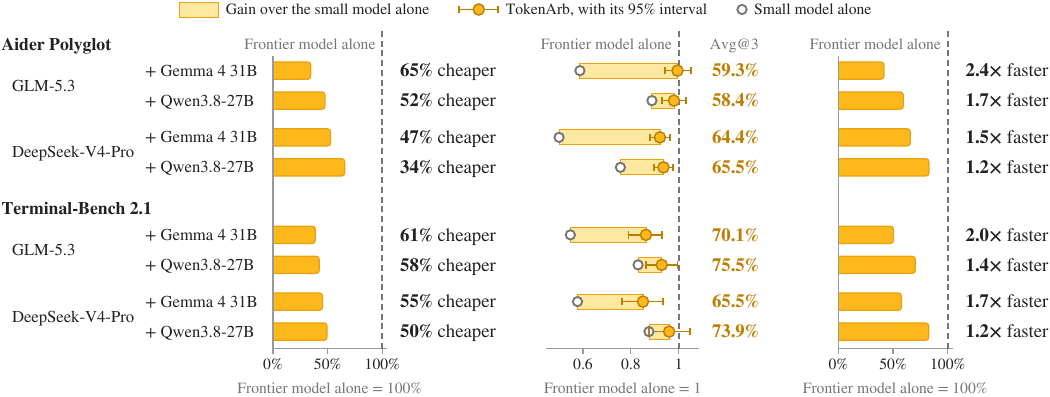}\par\vspace{-12pt}
\subfloat[Cost per task\label{fig:pareto-a}]{\hspace{238.8bp}}\hfill
\subfloat[Task success rate\label{fig:pareto-b}]{\hspace{105.6bp}}\hfill
\subfloat[Latency per task\label{fig:pareto-c}]{\hspace{119.28bp}}%
\else
\begin{tabular}{cccc}
\multicolumn{4}{c}{\includegraphics{figures/figure5.pdf}}\\
\hspace*{7em} & \textsf{(a) Cost per task} & \textsf{(b) Task success rate} & \textsf{(c) Latency per task}
\end{tabular}
\fi
\caption{Cost per task, task success rate and latency per task of \sys, relative to the frontier model alone.
The percentages in (b) are the absolute task success rates of \sys.}\label{fig:pareto}

\end{figure*}

Our main evaluation covers two frontier models, two small models and two agentic benchmarks.
Our findings are summarized as follows:
\begin{itemize}
\item Compared to the frontier model alone, \sys costs \textbf{34\nobreakdash--65\%} less per task, solves 85.1\nobreakdash--99.5\% as many tasks and yields \textbf{1.4\nobreakdash--2.9$\times$} as many solved tasks per dollar in all eight combinations (\S\ref{sec:eval-e2e}).
\item At the same cost per task, \sys solves \textbf{14\nobreakdash--44\%} more tasks than production routers (\S\ref{sec:eval-routers}).
\item Hedged offload reduces invalid replies by \textbf{62\nobreakdash--64\%}, and its additional attempts account for only 2\nobreakdash--10\% of the cost per task (\S\ref{sec:eval-hedge}).
\end{itemize}

\subsection{Experimental setup}

\paragraph{Models and benchmarks.}
We serve GLM-5.3 on four and DeepSeek-V4-Pro on eight AMD MI355X GPUs and each small model, Gemma~4~31B and Qwen3.8-27B, on one AMD MI300X GPU at a second provider.
\sys uses a threshold of $\theta = 0.05$ and $k = 3$ attempts in all combinations.
We run the terminus-2 agent \citep{terminal-bench} on the 225 coding exercises of Aider Polyglot and on the 87 Terminal-Bench~2.1 tasks that do not require hardware virtualization.
The tasks of Terminal-Bench~2.1 also cover system administration, data science, scientific computing and security \citep{terminal-bench}.

\paragraph{Baselines and metrics.}
We compare \sys to the frontier model alone, to each small model alone, to production routers \citep{vllmsemanticrouter2025,litellm2026,nvidiallmrouter2026}, to test-time scaling of the small model with parallel attempts and to the frontier model at a lower reasoning effort.
The \emph{task success rate} is the share of tasks that a system solves, averaged over three independent runs of every task (avg@3).
The \emph{cost per task} is the GPU cost of serving its tokens.
For each model and token type (fresh input, cached input and output), the cost per token is its GPU time, measured in production-grade deployments, multiplied by the hourly rental price of the GPU \citep{inferencex}.
We report intelligence per dollar as \emph{solved tasks per dollar}, the task success rate divided by the cost per task.
We report it together with the task success rate, since a small model alone is cheap but leaves many tasks unsolved.
The \emph{latency per task} is the time that a user waits for the replies of a task, excluding tool call execution times.
Appendix~\ref{app:setup} describes the setup.

\subsection{End-to-end performance}\label{sec:eval-e2e}

\paragraph{Cost per task.}
Figure~\panelref{fig:pareto-a}{fig:pareto}{a} shows that \sys reduces the cost per task by 34\nobreakdash--65\% across all eight combinations.
The entropy-triggered hand-off removes 39\nobreakdash--69\% of the frontier output per task, and the small-model tokens that replace it cost only 0.03\nobreakdash--0.10 times as much in total (\S\ref{sec:cost-model}).
With GLM-5.3, \sys is 52\nobreakdash--65\% cheaper on Aider Polyglot and 58\nobreakdash--61\% cheaper on Terminal-Bench~2.1.
With DeepSeek-V4-Pro, it is 34\nobreakdash--47\% cheaper on Aider Polyglot and 50\nobreakdash--55\% cheaper on Terminal-Bench~2.1.

\paragraph{Task success rate.}
On Aider Polyglot, \sys solves 92.2\nobreakdash--99.5\% as many tasks as the frontier model alone, and on Terminal-Bench~2.1, it solves 85.1\nobreakdash--96.0\% as many, as Figure~\panelref{fig:pareto-b}{fig:pareto}{b} shows.
It also solves more tasks than its small model alone in every combination.
With GLM-5.3 and Gemma~4~31B on Aider Polyglot, \sys removes 69\% of the frontier output, yet it solves 99.5\% as many tasks as GLM-5.3 alone, while Gemma~4~31B alone solves only 59\% as many.
This is because the frontier model opens every turn after it reads the latest result, and the small model continues from this opening.

\paragraph{Solved tasks per dollar.}
\sys yields 1.4\nobreakdash--2.9$\times$ as many solved tasks per dollar as the frontier model alone, as Figure~\ref{fig:tasks-per-dollar} shows.
The paired 95\% confidence interval of this gain lies above one in every combination.
The largest gain, 2.9$\times$, occurs with GLM-5.3 and Gemma~4~31B on Aider Polyglot.
In this combination, \sys solves 49\% of all tasks at a low cost, each for less than half of the mean cost per task of GLM-5.3 alone.
GLM-5.3 alone solves only 32\% of all tasks at such a low cost (Appendix~\ref{app:solved-cost}).

\paragraph{Latency per task.}
\sys also reduces the latency per task by 17\nobreakdash--58\%, a speedup of 1.2\nobreakdash--2.4$\times$, as Figure~\panelref{fig:pareto-c}{fig:pareto}{c} shows.
The committed attempt has fewer tokens than the frontier output that it replaces, while the others run alongside it.
A user obtains 1.1\nobreakdash--2.4$\times$ as many solved tasks per hour of waiting.

\subsection{Comparison to routers and test-time scaling}\label{sec:eval-routers}

\begin{figure}[t]
\centering
\ifdefined\XeTeXversion
\captionsetup[subfloat]{farskip=0pt,nearskip=2pt,captionskip=0pt}%
\includegraphics[width=\columnwidth]{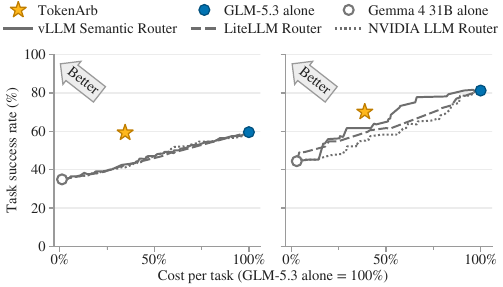}\par\vspace{-9pt}
\hspace*{0.1075\columnwidth}\subfloat[Aider Polyglot\label{fig:routers-a}]{\hspace{0.4104\columnwidth}}%
\hspace{0.0508\columnwidth}\subfloat[Terminal-Bench~2.1\label{fig:routers-b}]{\hspace{0.4104\columnwidth}}\hfill\null
\else
\begin{tabular}{cc}
\multicolumn{2}{c}{\includegraphics[width=\columnwidth]{figures/figure6.pdf}}\\
\textsf{(a) Aider Polyglot} & \textsf{(b) Terminal-Bench~2.1}
\end{tabular}
\fi
\caption{Task success rate and cost per task of \sys compared to production routers at varying routing thresholds, with \mbox{GLM-5.3} and Gemma~4~31B.}
\label{fig:routers}
\end{figure}

With GLM-5.3 and Gemma~4~31B, \sys is Pareto-optimal on both benchmarks compared to each model alone and to production routers, as Figures~\panelref{fig:routers-a}{fig:routers}{a} and~\panelref{fig:routers-b}{fig:routers}{b} show.
Neither test-time scaling of the small model nor the frontier model at its lowest reasoning effort solves as many tasks as \sys at the same or a lower cost.

\paragraph{Production routers.}
A router estimates the difficulty of each task and sends the task to GLM-5.3 if this estimate exceeds a threshold, and to Gemma~4~31B otherwise.
We evaluate the vLLM Semantic Router \citep{vllmsemanticrouter2025}, the LiteLLM Router \citep{litellm2026} and the NVIDIA LLM Router \citep{nvidiallmrouter2026} without additional training, each with its best-performing estimate of difficulty (Appendix~\ref{app:setup-baselines}).
Varying the threshold moves each router from Gemma~4~31B alone to GLM-5.3 alone.
To solve as many tasks as \sys, these routers cost 2.8\nobreakdash--2.9$\times$ as much on Aider Polyglot and 1.4\nobreakdash--2.1$\times$ as much on Terminal-Bench~2.1.
At the same cost per task, they solve 69.2\nobreakdash--71.7\% and 67.9\nobreakdash--75.9\% as many tasks as GLM-5.3 alone, compared to 99.5\% and 86.3\% for \sys.
This is because a router commits an entire task to one model, while every task benefits from the frontier model under \sys.
Despite these results, routers are orthogonal to \sys, since a router can select a \sys pair as one of its models.

\paragraph{Test-time scaling of the small model.}
This baseline applies the same test-time scaling to the small model as \sys, but without a frontier model.
Gemma~4~31B generates each entire turn in three parallel attempts, and the first valid attempt is committed.
This configuration costs only 2\% and 8\% as much as GLM-5.3 alone on the two benchmarks but solves less than 60\% as many tasks on both.
\sys runs the same number of attempts after an opening by the frontier model and solves 99.5\% and 86.3\% as many.

\paragraph{Lower reasoning effort.}
A lower reasoning effort also shortens the output of a frontier model, and \sys can be combined with any reasoning effort.
With GLM-5.3 at its lowest effort, \sys with Gemma~4~31B yields 1.6$\times$ as many solved tasks per dollar as GLM-5.3 alone at the same effort on Aider Polyglot and 2.0$\times$ as many on Terminal-Bench~2.1 (Appendix~\ref{app:effort}).
With the same small model, \sys at the highest effort already yields more solved tasks per dollar than GLM-5.3 alone at its lowest effort.

\subsection{Benefit of hedged offload}\label{sec:eval-hedge}

\begin{figure}[t]
\centering
\ifdefined\XeTeXversion
\captionsetup[subfloat]{farskip=0pt,nearskip=2pt,captionskip=0pt}%
\includegraphics[width=\columnwidth]{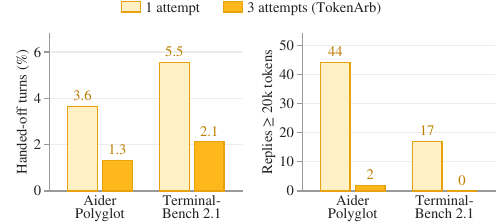}\par\vspace{-9pt}
\hspace*{0.0853\columnwidth}\subfloat[Invalid replies\label{fig:hedge-a}]{\hspace{0.41\columnwidth}}%
\hspace{0.0930\columnwidth}\subfloat[Extremely long replies\label{fig:hedge-b}]{\hspace{0.41\columnwidth}}\hfill\null
\else
\begin{tabular}{cc}
\multicolumn{2}{c}{\includegraphics[width=\columnwidth]{figures/figure7.pdf}}\\
\textsf{(a) Invalid replies} & \textsf{(b) Extremely long replies}
\end{tabular}
\fi
\caption{Invalid replies with Gemma~4~31B and extremely long replies with Qwen3.8-27B by the number of parallel attempts, with GLM-5.3 as the frontier model.}\label{fig:hedge}

\end{figure}

\paragraph{Invalid replies.}
In our evaluation, a reply is invalid if the terminus-2 agent cannot parse an action from it.
With GLM-5.3 and Gemma~4~31B, a single attempt yields an invalid reply in 3.6\% of the handed-off turns on Aider Polyglot and 5.5\% on Terminal-Bench~2.1, as Figure~\panelref{fig:hedge-a}{fig:hedge}{a} shows.
Three attempts reduce this share to 1.3\% and 2.1\%, a reduction of 64\%~and~62\%.

\paragraph{Extremely long replies.}
Hedged offload also removes nearly all extremely long replies.
In such a reply, the small model enters a loop of repeated text or continues to reason for tens of thousands of tokens.
A long decode not only increases the cost but also adds considerable latency to the task, since tokens are generated one after another.
Figure~\panelref{fig:hedge-b}{fig:hedge}{b} shows that, with GLM-5.3 and Qwen3.8-27B, three attempts reduce the number of committed replies with at least 20,000 tokens from 44 to 2 on Aider Polyglot and from 17 to 0 on Terminal-Bench~2.1.
\sys stops a long attempt once another attempt completes the turn.
With Gemma~4~31B, only four such replies occur across both benchmarks with a single attempt, and none with three.

\paragraph{Cost.}
The additional attempts account for only 2\nobreakdash--10\% of the cost per task across all eight combinations.

\subsection{Additional results}

Appendix~\ref{app:gain} derives the cost analysis of \S\ref{sec:cost-model}, and Appendix~\ref{app:saving} examines the sources of the saving.
Prior hybrid decoders cost more or solve fewer tasks than \sys (Appendix~\ref{app:decoders}).
Appendix~\ref{app:theta} examines the hand-off threshold.
On a clinical benchmark, with another agent and small model, \sys solves as many tasks as GLM-5.3 alone (Appendix~\ref{app:deployments}).
The same appendix shows that a shared small-model deployment serves \sys like any other user and that the other users are served as before.
Appendix~\ref{app:case} follows one task turn by turn.
\section{Discussion}

\paragraph{Selection of a model pair.}
The small model with the higher task success rate is not necessarily the better partner, since it also has to continue the text of another model (\S\ref{sec:challenges}).
On Aider Polyglot, Qwen3.8-27B alone solves more tasks than Gemma~4~31B alone.
With Gemma~4~31B, however, \sys costs 65\% less than GLM-5.3 alone and solves 99.5\% as many tasks.
With Qwen3.8-27B, it costs 52\% less and solves 98.0\% as many tasks.
Our design allows a provider to try any pair of frontier and small models on its own workload and to select the most suitable one.

\paragraph{Small models outside the data center.}
The small model can also run near the user while the frontier model remains with an inference provider.
This placement is possible because our design exchanges only text between the two models, which requires no fast interconnect (\S\ref{sec:overlay}).
Prior work shows that a consumer GPU of the user can take part in serving a large model \citep{specedge}.
On such a GPU, a small-model token can cost less than in a data center, which would reduce the cost ratio $\rho$ and increase the saving.
\section{Related Work}

\paragraph{Speculative decoding.}
Speculative decoding accelerates a large model with a cheap drafter, where the drafted tokens are verified by the large model \citep{leviathan2023fast,chen2023accelerating,miao2024specinfer,cai2024medusa,li2024eagle}.
Later work places the drafter on edge GPUs \citep{specedge}, relaxes the verification \citep{speccascades2025,judgedecoding2025} or speculates on the steps of an agent \citep{isp2024,specactions2025}.
These methods accelerate the frontier model or the agent, while \sys shortens the output of the frontier model.
Both approaches can be combined, and the deployments in our measurements already run with speculative decoding.

\paragraph{Routing and agent systems.}
Routers and cascades select the model that answers each query, mostly with a trained predictor or a judge \citep{chen2023frugalgpt,ong2024routellm,aggarwal2023automix,hybridllm2024,ding2025bestroute}.
For agents, recent systems switch models between turns \citep{agserve2025,mtrouter2026} or escalate to a larger model when a step is uncertain or a task fails \citep{stepgate2026,leash2026,zhou2026timeoutcascades}.
Others hand a task off once from a capable to an efficient model \citep{agentbaton2026} or divide it between a planning and an executing model \citep{aiderarchitect2024,minions2025}.
In these systems, each model generates complete responses, while \sys divides a turn between two models.
The two approaches are orthogonal, since \sys appears as a single model that a router or an agent system can use.

\paragraph{Hybrid decoders.}
Hybrid decoders generate a single response with a small and a large model.
In one group, the large model or a trained router evaluates the tokens or reasoning steps of the small model, and the large model regenerates those that are rejected \citep{bild2023,pan2025specreason,maheswaran2025arbitrage,speccot2025}.
A second group switches between the models at a signal, such as the entropy or confidence of a model \citep{rstitch2025,ead2025,glimprouter2026,steer2026,trigreason2026}, a cue or a sentence boundary in the text \citep{relaygen2026,foreal2025,specthinking2025} or the decision of a trained component \citep{r2r2025,citer2025,splitreason2025,relayllm2026,colm2024}.
In a third group, the large model guides the small model with a plan or a short hint \citep{cope2025,tandem2026}, with a prefix of its response whose length a trained predictor selects \citep{shepherding2026}, or with its internal states \citep{tandemtransformers2024,bridgekv2026}.
Most hybrid decoders keep the large model involved throughout the response or train a component for each pair of models.
\sys instead makes at most one hand-off per turn and needs neither a check by the large model nor a trained component.

\paragraph{Test-time scaling.}
Repeated sampling and self-consistency increase the number of attempts of one model \citep{brown2024monkeys,snell2024scaling,wang2022selfconsistency}.
With more attempts, a smaller model can outperform a larger one on math problems at equal compute \citep{computeoptimal2024}.
Early exit, budget forcing and trace pruning adjust the length of the output \citep{deer2025,dynasor2024,specgen2026,s1_2025,deepconf2025}.
Other systems aggregate parallel attempts with a larger model or a verifier \citep{a2r2025,parallelagentteams2026}, stop the remaining attempts once one or a few finish \citep{ffs2025,shortmk2025} or inform an agent of its tool-call budget \citep{bats2026}.
These methods scale one model or aggregate complete answers.
In \sys, two models scale in opposite directions within a turn.
Methods that scale a single model are orthogonal to \sys, since they can also be applied to its small model.
\section{Conclusion}

With asymmetric test-time scaling, \sys raises the intelligence per dollar of long-horizon agents.
The entropy-triggered hand-off stops the frontier model once its entropy remains low, and hedged offload assigns the remainder of the turn to parallel attempts of a small model.
The deployment overlay makes this division possible for any pair of models served on existing deployments.
On eight combinations of models and benchmarks, \sys lowers the cost of a task by \textbf{34\nobreakdash--65\%}, while the agent still solves 85.1\nobreakdash--99.5\% as many tasks as with the frontier model alone.
Each dollar yields \textbf{1.4\nobreakdash--2.9$\times$} as many solved tasks.
Agents already run overnight and for days, and asymmetric test-time scaling serves them at a lower cost and in less time.
\section*{Impact Statement}

\sys improves the economics of long-horizon agents.
Users now give agents work that spans hours or days \citep{anthropic2025harnesses}, and hundreds of agents have worked on a single project for weeks \citep{cursor2026longrunning}.
\sys makes such work cheaper and faster on the deployments that inference providers already operate.
It can become the underlying serving system for long-running agents and adopt new models as they are released.
Its lower cost can bring frontier intelligence to people who cannot afford it today.

\section*{AI Disclosure Statement}

We used generative AI throughout this project, and we describe each use below.
Generative AI was involved in writing most of the code, including the serving code, our ports of prior methods, and the analysis scripts.
It also helped search the literature, proposed experiments as a brainstorming partner, helped prepare initial drafts of the text, and suggested changes to its wording and grammar for clarity.
None of the reported numbers is an AI estimate.
Every result is measured from our benchmark runs.
The authors set the research direction, made every design and experiment decision, reviewed all code and text, and take full responsibility for the paper.

\setlength{\bibsep}{4.5pt plus 2pt minus 2pt}%

\clearpage
\appendix
\counterwithin{table}{section}
\counterwithin{figure}{section}
\renewcommand{\theHtable}{app.\thetable}
\renewcommand{\theHfigure}{app.\thefigure}
\section{Theoretical gain}\label{app:gain}

This appendix derives Equation~\ref{eq:gain}, compares its approximation to our measurements and applies the equation beyond our model pairs.

\subsection{Derivation}

Over a task, the frontier model alone generates $N_0$ output tokens.
At a GPU cost of $c_F$ per frontier output token, its decode costs $W_0 = N_0 c_F$, and its prefill costs $R_0$.

Under \sys, the frontier model generates $N_F$ output tokens and the small model generates $N_S$ output tokens, counted over all $k$ attempts (\S\ref{sec:racing}).
We define the saved share $\omega = 1 - N_F/N_0$, the token ratio $\lambda = N_S/(N_0 - N_F)$ and the cost ratio $\rho = c_S/c_F$, where $c_S$ is the GPU cost of a small-model output token.
The decode of the frontier model then costs $W_F = N_F c_F = (1-\omega)W_0$, and the decode of the small model costs $W_S = N_S c_S = \rho\lambda\omega W_0$.

$R_F$ and $R_S$ denote the prefill cost of the frontier model and of the small model over the task under \sys.
The sum of these four terms, divided by $C_0 = R_0 + W_0$, gives Equation~\ref{eq:gain} exactly.
Since $\omega$ is measured over the entire task, it already includes any change in the number of turns.

\subsection{Break-even and approximation}

\paragraph{Break-even.}
\sys costs less than the frontier model alone when $R_S + W_S + (R_F - R_0) < \omega W_0$.
At fixed token counts, a change in the price of the small model scales both $W_S$ and $R_S$ with $\rho$, and \sys costs less for every $\rho$ below
\begin{equation*}
\rho^* = \frac{\omega W_0 - (R_F - R_0)}{(W_S + R_S)/\rho}.
\end{equation*}
Across the eight combinations of our evaluation, $\rho^*$ is 9.0\nobreakdash--22.2 times as high as the measured $\rho$.
\sys remains cheaper even if a small-model token costs several times as much as in our measurements.
At twice the measured cost of a small-model token, it still costs 31\nobreakdash--62\% less than the frontier model alone.

\begin{table}[ht]
\caption{Measured cost terms and savings of \sys.}\label{tab:app-gain-cells}
\centering\scriptsize\setlength{\tabcolsep}{3pt}
\begin{tabular}{@{}lccccccc@{}}
\toprule
Combination & $\omega$ & $\lambda$ & $\rho$ & $\frac{R_0}{W_0}$ & $\frac{R_F+R_S}{W_F+W_S}$ & \multicolumn{2}{c}{Saving} \\
\cmidrule(l){7-8}
 & & & & & & Approx. & Meas. \\
\midrule
\multicolumn{8}{@{}l}{\textit{GLM-5.3 on Aider Polyglot}} \\
\;+ Gemma~4~31B & 0.69 & 0.52 & 0.050 & 1.1\% & 6.6\% & 67\% & 65\% \\
\;+ Qwen3.8-27B & 0.57 & 0.68 & 0.060 & 1.1\% & 5.5\% & 54\% & 52\% \\
\midrule
\multicolumn{8}{@{}l}{\textit{DeepSeek-V4-Pro on Aider Polyglot}} \\
\;+ Gemma~4~31B & 0.52 & 1.44 & 0.036 & 2.2\% & 6.8\% & 50\% & 47\% \\
\;+ Qwen3.8-27B & 0.39 & 1.38 & 0.043 & 2.2\% & 6.1\% & 37\% & 34\% \\
\midrule
\multicolumn{8}{@{}l}{\textit{GLM-5.3 on Terminal-Bench~2.1}} \\
\;+ Gemma~4~31B & 0.66 & 0.73 & 0.050 & 2.1\% & 9.2\% & 64\% & 61\% \\
\;+ Qwen3.8-27B & 0.66 & 1.62 & 0.060 & 2.1\% & 6.2\% & 59\% & 58\% \\
\midrule
\multicolumn{8}{@{}l}{\textit{DeepSeek-V4-Pro on Terminal-Bench~2.1}} \\
\;+ Gemma~4~31B & 0.59 & 0.79 & 0.036 & 4.4\% & 10.6\% & 57\% & 55\% \\
\;+ Qwen3.8-27B & 0.57 & 2.03 & 0.043 & 4.4\% & 7.7\% & 52\% & 50\% \\
\bottomrule
\end{tabular}
\end{table}

\paragraph{Approximation.}
Omitting the prefill from Equation~\ref{eq:gain} yields Equation~\ref{eq:approx} (\S\ref{sec:cost-model}).
As Table~\ref{tab:app-gain-cells} shows, prefill costs only 1.1--4.4\% as much as decode for the frontier model alone and 5.5--10.6\% as much for \sys.
The approximate saving remains within 3 points of the measured saving in every combination.

\subsection{Range of the saving}

\begin{figure}[t]
\centering
\includegraphics[width=\columnwidth]{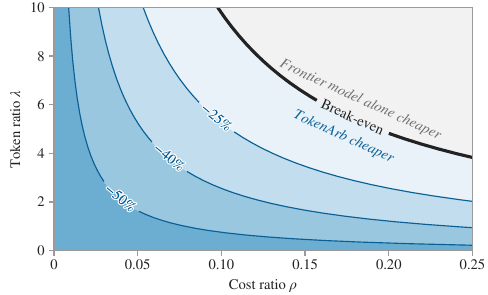}%
\caption{Change in cost per task from the frontier model alone to \sys by Equation~\ref{eq:gain}, over the cost ratio $\rho$ and the token ratio $\lambda$, at $\omega = 0.6$.}\label{fig:gain-map}
\end{figure}

\sys costs less than the frontier model alone over a wide range of cost and token ratios, as Figure~\ref{fig:gain-map} shows for $\omega = 0.6$, close to the mean of the combinations in Table~\ref{tab:app-gain-cells}.
The combinations of our evaluation lie far from the break-even line, with $\rho$ of at most 0.060 and $\lambda$ of at most 2.03.
For the prefill costs, the figure assumes one illustrative turn, in which the frontier model alone generates 3,000 tokens and processes a context of 32k tokens, of which 2k are new.
The small model processes a context of about the same size, the action of the committed attempt adds 300 tokens to the frontier input, and a decode token costs as much as 20 fresh or 200 cached prefill tokens.
This turn gives $R_0 = 0.083\,W_0$, $R_F = 0.088\,W_0$ and $R_S = 0.083\,\rho W_0$.
With these prefill costs and the measured $\omega$, $\lambda$ and $\rho$ of any combination in Table~\ref{tab:app-gain-cells}, Equation~\ref{eq:gain} yields a smaller saving than we measure.
Figure~\ref{fig:gain-map} is therefore conservative.
\FloatBarrier
\section{Extended setup}\label{app:setup}

\subsection{Pseudocode of a turn}

Algorithm~\algref{1} describes one turn under \sys (\S\ref{sec:design-atts}).
All entropies use the natural logarithm and are given in nats.
At the start of a turn, the mean covers the tokens generated so far, and the first eight tokens cannot trigger a hand-off.

\medskip
\noindent\begin{minipage}{\columnwidth}
\refstepcounter{tralgorithm}\label{alg:turn}%
\footnotesize
\hrule height 0.8pt\relax
\vspace{2.5pt}
\noindent\textbf{Algorithm~\thetralgorithm}\enspace One turn under \sys
\vspace{2.5pt}
\hrule height 0.4pt\relax
\vspace{3pt}
\noindent\textbf{Input}\enspace transcript $x$, threshold $\theta$, window $w = 64$, attempts $k$
\begin{list}{\arabic{tralgline}}{\usecounter{tralgline}\setlength{\leftmargin}{1.5em}\setlength{\labelwidth}{1.0em}\setlength{\labelsep}{0.5em}\setlength{\itemsep}{0.6pt}\setlength{\parsep}{0pt}\setlength{\topsep}{2pt}\setlength{\partopsep}{0pt}\renewcommand{\makelabel}[1]{\hfill\scriptsize #1}}
\item Stream the frontier model's reply $y$ to $x$ with log-probabilities
\item \textbf{for} each new token $y_t$ \textbf{do}
\item \quad $H_t \gets$ entropy of the top-20 distribution of $y_t$
\item \quad $m_t \gets$ mean of the last $w$ values of $H$
\item \quad \textbf{if} $m_t < \theta$ and $t > 8$ \textbf{then} stop, \textbf{go to} line 8
\item \textbf{end for}
\item \textbf{return} $y$ \hfill $\triangleright$ no hand-off in this turn
\item Send $k$ requests that continue $x, y$ to the small model
\item $c \gets$ the first valid attempt \hfill $\triangleright$ commit rule in \S\ref{sec:racing}
\item \textbf{if} none is valid \textbf{then} $c \gets$ first attempt that terminated on its own
\item \textbf{if} none terminated \textbf{then return} a new reply of the frontier model to $x$
\item Stop the attempts that are still running
\item \textbf{return} $y, c$ as one reply
\end{list}
\vspace{1pt}
\hrule height 0.8pt\relax
\end{minipage}

\subsection{Serving stacks}

We serve the frontier models with optimized production builds of SGLang and the small models with public ROCm Docker images of SGLang and vLLM.
All models reuse their prefix cache on the GPU, and the frontier models extend it to host memory.

\paragraph{Requests.}
Unless stated otherwise, every model is set to its highest reasoning effort, both alone and in \sys.
All models sample with their recommended parameters, a temperature of 1.0, a top-p of 0.95 and a top-k of 64 for Gemma~4~31B and 20 for Qwen3.8-27B.

\paragraph{Context window.}
The frontier models serve a context window of 1M tokens and the small models one of 256K tokens.
Once a transcript exceeds the context window of the small model, \sys generates the following turns with the frontier model alone.

\subsection{Agent harness}

We run both benchmarks through harbor 0.20.0 and its terminus-2 agent from the authors of Terminal-Bench \citep{terminal-bench}.
The harness parses one action from each reply, executes it and appends the action and the output of the terminal to the transcript.
Under this harness, DeepSeek-V4-Pro alone and GLM-5.3 alone reach a task success rate of 77.0\% and 81.2\% on Terminal-Bench~2.1.
On Aider Polyglot, the two models reach 69.9\% and 59.6\%.
We block internet access during the Aider Polyglot runs, which prevents the agent from retrieving published solutions.
Terminal-Bench~2.1 permits internet access, since some of its tasks require it.
We do not limit the output length of any model in these runs.

\subsection{Metrics and statistics}

\paragraph{Cost per task.}
The token counts originate from the counters of each server and include stopped small-model attempts.
We count the shared prompt of parallel attempts once.
We measure the GPU time per token of every model with speculative decoding and sum it over all GPUs of the instance.
For this measurement, we use a deployment optimized for each model, with SGLang for the frontier models and vLLM for the small models.
The hourly price under a three-year rental is \$2.90 for an MI355X and \$1.30 for an MI300X \citep{inferencex}.

\paragraph{Latency per task.}
We obtain the latency per task from token counts and serving speeds, and we exclude the execution time of the tools, which depends on the environment of the user.
We measure each server at a number of concurrent requests that satisfies a service-level objective (SLO) of 30 tokens per second per request, and we evaluate the decode latency of every model at this SLO.
Prefill runs at the measured speed of each server.
For each hand-off, we count the committed attempt.
If no attempt is stopped, the turn waits for all of them, and we count the longest.

\paragraph{Intervals.}
All intervals are 95\% confidence intervals from bootstrap resampling over tasks \citep{koehn2004statistical}, and comparisons of two systems use paired resampling on the same tasks.
All ratios are computed from unrounded values.

\subsection{Baselines}\label{app:setup-baselines}

\paragraph{Production routers.}
We evaluate the vLLM Semantic Router 0.5.0, the LiteLLM Router 1.114.2 and the NVIDIA LLM Router with their released classifiers and scorers.
Each router estimates the difficulty of a task once from its instruction.
The vLLM Semantic Router and the LiteLLM Router each provide two estimates, and Figure~\ref{fig:routers} shows the one that solves more tasks at the cost per task of \sys on each benchmark.
The task success rate and the cost per task of a router combine the results of GLM-5.3 alone and Gemma~4~31B alone on the tasks that it sends to each model.

\paragraph{Prior hybrid decoders.}
We port SpecReason and RelayGen from their official code and implement R-Stitch, whose code is not released, from its paper.
As in all other runs, we do not limit the output length of these decoders, although their original evaluations do.
In SpecReason \citep{pan2025specreason}, the small model generates the turn step by step, and the frontier model rates each step from 0 to 9 and regenerates any step rated below 7.
In RelayGen \citep{relaygen2026}, the frontier model generates the reasoning, and the small model completes the sentence whenever the frontier model generates a cue word such as \textit{Thus}.
The small model also generates the text after the reasoning.
In R-Stitch \citep{rstitch2025}, the small model generates until its entropy exceeds a threshold, and the frontier model then generates until its first confident token.
We select this threshold on a part of the evaluated tasks before the comparison.
Our implementation of R-Stitch exchanges text, since the two models do not share a tokenizer.
Unlike the original, it has to send the entire context again at each switch between the models.
Almost all of its cached input comes from this repetition.
We therefore do not count cached input in the cost of R-Stitch.

\subsection{Benchmark subsets}\label{app:setup-subsets}

The comparison to prior hybrid decoders and the selection of $\theta$ use Aider Polyglot\textit{-30} and Terminal-Bench~2.1\textit{-20}, subsets of 30 and 20 tasks.
We selected both subsets such that the task success rate of GLM-5.3 and of each small model alone in an earlier run remained close to that on the full benchmark.
On these subsets, GLM-5.3 alone reaches a task success rate of 56.7\% and 81.7\%, compared to 59.6\% and 81.2\% on the full benchmarks.
The subsets contain few of the longest tasks, on which \sys saves the most, and the saving on the subsets is smaller than on the full benchmarks.
\FloatBarrier
\section{Additional results}

\subsection{Sources of the saving}\label{app:saving}

\begin{figure}[t]
\centering
\includegraphics[width=\columnwidth]{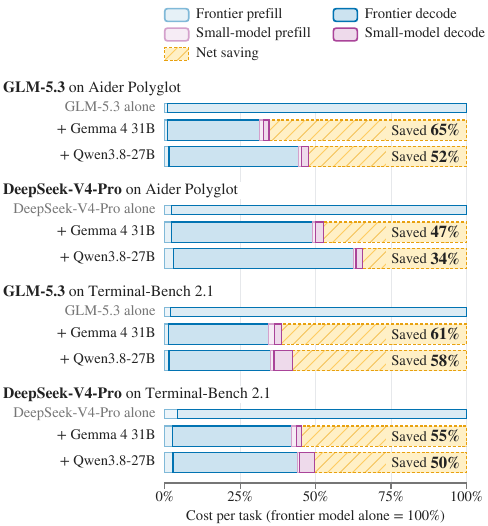}%
\caption{Prefill and decode cost per task, relative to the frontier model alone.}
\label{fig:saving-a}
\end{figure}

Figure~\ref{fig:saving-a} shows that the saving originates from the frontier decode that \sys removes.
On Terminal-Bench~2.1, GLM-5.3 alone spends 98\% of its cost per task on decode.
With Gemma~4~31B, \sys spends only 33\% of this cost per task on the frontier decode and 4\% on all attempts of the small model.
Across the eight combinations, the cost of the frontier decode decreases by 39\nobreakdash--69\%, while the number of turns per task is 0.79\nobreakdash--1.22 times that of the frontier model alone.
Most of the saving therefore originates from a lower cost per turn rather than from fewer turns.

\subsection{Task success rate at each cost}\label{app:solved-cost}

\begin{figure}[t]
\centering
\includegraphics[width=\columnwidth]{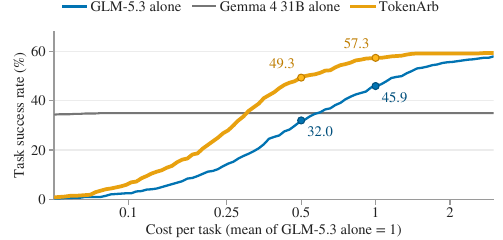}%
\caption{Task success rate at or below each cost per task on Aider Polyglot, with GLM-5.3 and Gemma~4~31B.}
\label{fig:solved-cost}
\end{figure}

With GLM-5.3 and Gemma~4~31B on Aider Polyglot, \sys solves more tasks than either model alone over a wide range of cost per task, as Figure~\ref{fig:solved-cost} shows.
We price each run of a task from its own token counts and count the run as solved at a given cost if it solves the task for at most this cost.
\sys leads both models from 0.31$\times$ to 3$\times$ the mean cost per task of GLM-5.3 alone.
GLM-5.3 alone solves many of its tasks only at a high cost, while most of the tasks that \sys solves require only a low one.

\subsection{Prior hybrid decoders}\label{app:decoders}

\begin{figure}[t]
\centering
\ifdefined\XeTeXversion
\captionsetup[subfloat]{farskip=0pt,nearskip=2pt,captionskip=0pt}%
\includegraphics[width=\columnwidth]{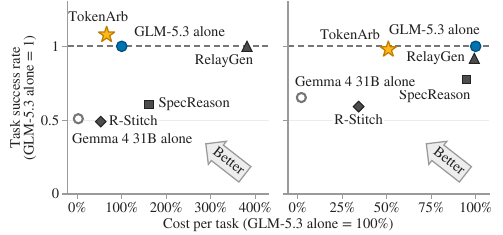}\par\vspace{-9pt}
\hspace*{0.1343\columnwidth}\subfloat[Aider Polyglot\textit{-30}\label{fig:granularity-c}]{\hspace{0.4000\columnwidth}}%
\hspace{0.0388\columnwidth}\subfloat[Terminal-Bench~2.1\textit{-20}\label{fig:granularity-d}]{\hspace{0.4000\columnwidth}}\hfill\null
\else
\begin{tabular}{cc}
\multicolumn{2}{c}{\includegraphics[width=\columnwidth]{figures/figureC3.pdf}}\\
\textsf{(a) Aider Polyglot\textit{-30}} & \textsf{(b) Terminal-Bench~2.1\textit{-20}}
\end{tabular}
\fi
\caption{Task success rate and cost per task of prior hybrid decoders and \sys, with GLM-5.3 and Gemma~4~31B.}\label{fig:granularity}

\end{figure}

With GLM-5.3 and Gemma~4~31B, prior hybrid decoders either save little or no cost or solve far fewer tasks than the frontier model alone, as Figures~\panelref{fig:granularity-c}{fig:granularity}{a} and~\panelref{fig:granularity-d}{fig:granularity}{b} show.
RelayGen solves 100\% and 92\% as many tasks as GLM-5.3 alone on Aider Polyglot\textit{-30} and Terminal-Bench~2.1\textit{-20} (Appendix~\ref{app:setup-subsets}).
It costs 3.8 times as much on the former, where extremely long replies account for most of its cost, and about as much on the latter.
SpecReason solves only 61\% and 78\% as many tasks.
It costs 1.6 and 0.95 times as much, and such replies account for most of its cost on both subsets.
R-Stitch reduces the cost, but it solves fewer tasks than Gemma~4~31B alone on both subsets.
On the same tasks, \sys costs 34\% and 49\% less than GLM-5.3 alone and solves 108\% and 98\% as many tasks.
Its frontier model does not verify the remainder, and each turn has at most one hand-off, which limits both the frontier output and the number of requests per turn.

\subsection{Hand-off threshold}\label{app:theta}

\begin{figure}[t]
\centering
\includegraphics[width=\columnwidth]{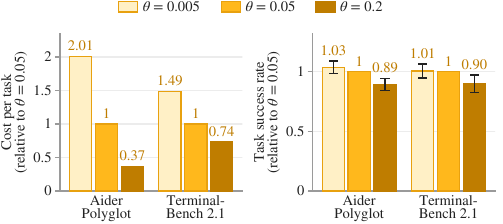}%
\caption{Cost per task and task success rate by hand-off threshold $\theta$, relative to $\theta = 0.05$, with GLM-5.3 and Gemma~4~31B.}\label{fig:theta}
\end{figure}

The threshold $\theta$ balances the cost per task and the task success rate, since a higher threshold ends the opening of a turn earlier.
Before the main evaluation, we evaluated three or four thresholds between 0.02 and 0.5 for each model pair on both subsets.
We selected $\theta = 0.05$, since among these it yielded the highest task success rate on average over both subsets for each of the four pairs.
On the 195 and 67 tasks outside both subsets, \sys costs 35\nobreakdash--67\% less than the frontier model alone across all eight combinations and yields, as on the full benchmarks, 1.4\nobreakdash--2.9$\times$ as many solved tasks per dollar.
For GLM-5.3 and Gemma~4~31B, Figure~\ref{fig:theta} compares this threshold to a lower and a higher one on the full benchmarks.
With a threshold of 0.005, \sys costs 2.0 and 1.5 times as much as with 0.05 on Aider Polyglot and Terminal-Bench~2.1 but solves at most 3\% more tasks.
With a threshold of 0.2, it costs 63\% and 26\% less than with 0.05 but solves 11\% and 10\% fewer tasks.
With a single threshold, the length of the opening adapts to each turn.
In the main evaluation, GLM-5.3 generates about 200 tokens before a hand-off at the 10th percentile and about 4,000 tokens at the 90th percentile, and 13\nobreakdash--24\% of its turns, depending on the combination, are never handed off.

\subsection{Lower reasoning effort}\label{app:effort}

\sys also raises the solved tasks per dollar when GLM-5.3 runs at its lowest reasoning effort.
On Aider Polyglot and Terminal-Bench~2.1, \sys with Gemma~4~31B costs 38\% and 54\% less than GLM-5.3 alone at the same effort.
It solves 97\% and 93\% as many tasks.
With Qwen3.8-27B, \sys costs 20\% and 37\% less and solves 102\% as many tasks on both benchmarks.

\subsection{Other tasks and deployments}\label{app:deployments}

\begin{figure}[t]
\centering
\includegraphics[width=\columnwidth]{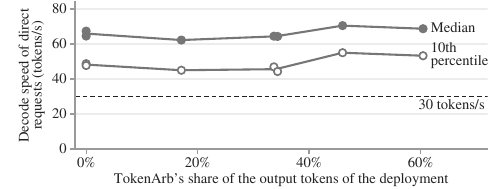}%
\caption{Decode speed of direct requests on a DeepSeek-V4.1-Flash deployment that also serves \sys.}
\label{fig:deployments}
\end{figure}

\paragraph{Clinical tasks.}
\sys also applies to agents in other domains.
We pair GLM-5.3 with GLM-5.3 Flash \citep{glm5} on the 300 clinical tasks of MedAgentBench \citep{medagentbench}, with Codex \citep{codex} as the agent.
Over three runs, \sys solves 103\% as many tasks as GLM-5.3 alone, with a 95\% confidence interval of 97\nobreakdash--109\%.
GLM-5.3 Flash alone solves 92\% as many, and \sys reduces the output of GLM-5.3 by 65\%.
These runs use one attempt per turn and a threshold of 0.75 nats, which we selected for this pair on 15 Terminal-Bench~2.1 tasks.

\paragraph{Shared deployment.}
The deployment of the small model can continue to serve its own users, since each attempt is an ordinary request.
We load a deployment of DeepSeek-V4.1-Flash \citep{deepseekv41flash} with direct requests from recorded coding-agent sessions of AgentX \citep{agentx} and replace an increasing part of them with the attempts of \sys, which pairs this model with GLM-5.3 on Terminal-Bench~2.1.
As Figure~\ref{fig:deployments} shows, the remaining direct requests decode at a median of 62\nobreakdash--70 tokens per second, compared to 66 without \sys, while \sys accounts for up to 60\% of the output tokens of the deployment.
In every setting, at least 90\% of the direct requests exceed 44 tokens per second, above our SLO of 30 tokens per second.
\FloatBarrier
\twocolumn[{%
\section{Case study: TokenArb in action}\label{app:case}
\centering
\expandafter\def\csname @captype\endcsname{figure}%
\subfloat[Output tokens of each turn on one scale, with the median run of three for GLM-5.3 alone.\label{fig:app-case-a}]{\includegraphics{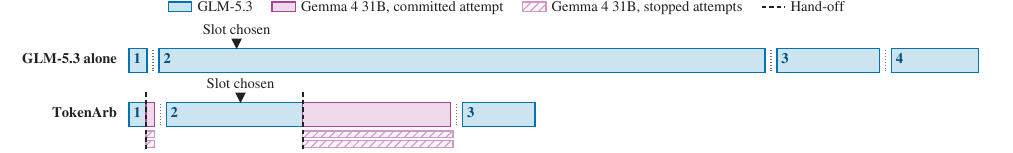}}%
\par
\subfloat[The hand-off in turn~2.
The last tokens of GLM-5.3 are followed by the first tokens of Gemma~4~31B, and the chart shows the mean entropy that the hand-off rule compares to $\theta$.
{[\dots]} marks omitted text, and $\hookleftarrow$ marks a newline.\label{fig:app-case-b}]{\includegraphics{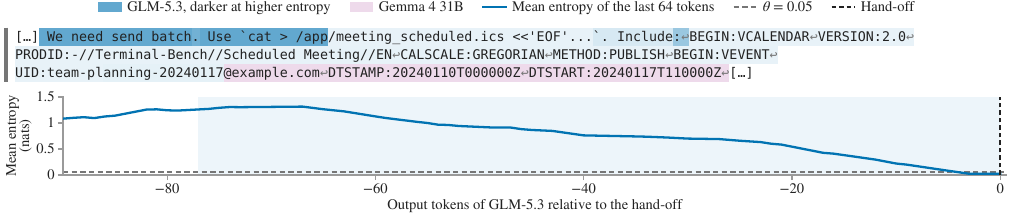}}%
\par
\subfloat[Output tokens, cost per task and latency per task.
The bar of GLM-5.3 alone is the mean of its three runs.\label{fig:app-case-c}]{\includegraphics{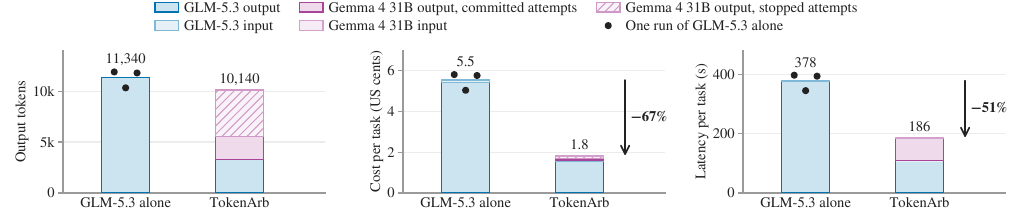}}%
\par\vskip 4pt%
\caption{One Terminal-Bench~2.1 task, \texttt{constraints-scheduling}, run by \sys with GLM-5.3 and Gemma~4~31B and by GLM-5.3 alone.
All runs solve the task.}

\vskip 0.12in
}]

\paragraph{Task.}
We illustrate \sys with a task of Terminal-Bench~2.1, \texttt{constraints-}\allowbreak\texttt{scheduling}.
The agent reads the calendars of three people from files and writes the earliest valid one-hour meeting slot to a calendar file.
The task ends when the agent marks it as complete and confirms this in the next turn.

\paragraph{Turns.}
As Figure~\ref{fig:app-case-a} shows, GLM-5.3 alone requires four turns, in which it prints the calendars, selects the slot and writes the file, marks the task as complete and confirms this.
In the run shown, it selects the slot after about 1,100 tokens of turn~2 and then generates about 7,700 more tokens in the same turn.
\sys requires three turns.
In turn~1, GLM-5.3 generates the opening, and Gemma~4~31B generates the commands that print the calendars.
In turn~2, GLM-5.3 selects the slot at token 1,077 and is stopped at token 1,977, while it composes the file in its reasoning.
Gemma~4~31B continues this text, writes the file and marks the task as complete.
In turn~3, the mean entropy stays above $\theta$, and GLM-5.3 confirms the completion.

\paragraph{Hand-off.}
As Figure~\ref{fig:app-case-b} shows, the mean entropy in turn~2 is high while GLM-5.3 determines the command that writes the calendar file.
It falls below $\theta$ once GLM-5.3 has generated the first lines of this file.
Gemma~4~31B continues these lines from the next character.

\paragraph{Cost and latency.}
As Figure~\ref{fig:app-case-c} shows, \sys generates 11\% fewer output tokens than the three runs of GLM-5.3 alone on average, and the output of GLM-5.3 decreases by 71\%.
Gemma~4~31B generates 6,866 of the 10,140 tokens, of which 4,601 belong to stopped attempts.
The cost per task decreases by 67\%, nearly as much as the output of GLM-5.3, since an output token costs only 0.05 times as much on Gemma~4~31B.
The latency per task decreases by 51\%.

\end{document}